\documentclass[11pt]{article}

\usepackage[preprint]{acl}

\usepackage{times}
\usepackage{latexsym}
\usepackage{amsmath,amssymb}

\usepackage[T1]{fontenc}

\usepackage[utf8]{inputenc}

\usepackage{microtype}

\usepackage{inconsolata}

\usepackage{graphicx}
\usepackage{tikz}
\usepackage{pgfplots}
\pgfplotsset{compat=1.18}

\colorlet{ldblue}{blue!75}
\colorlet{ldred}{red!75}
\pgfplotsset{
  ld axis/.style={scale only axis, axis x line*=bottom, axis y line*=left, tick align=outside,
    axis line style={thin}, tick style={thin}, ymajorgrids,
    grid style={gray!22}, scaled ticks=false, clip=false,
    tick label style={font=\scriptsize}, label style={font=\scriptsize},
    title style={font=\footnotesize\bfseries}, yticklabel style={/pgf/number format/fixed}},
  ld series/.style={line width=.8pt,mark=*,mark size=.85pt},
  ld selected/.style={only marks,mark=o,mark size=2pt,
    mark options={solid,fill=white,line width=.8pt}},
}
\tikzset{
  ld value/.style={anchor=south,inner sep=1.2pt,font=\tiny},
  ld interval/.style={anchor=north,align=center,inner sep=0,font=\tiny},
}
\newcommand{\LDResultLegend}[1]{%
  \tikz\fill[ldblue] (0,0) rectangle (.32,.13);\enspace #1\qquad
  \tikz\fill[ldred] (0,0) rectangle (.32,.13);\enspace RLCR%
}
\newcommand{\LDMainResultBars}{%
\LDResultLegend{LD-SFT}\\[1mm]%
\begin{tikzpicture}%
\begin{axis}[ld axis,width=.87\linewidth,height=2.25cm,%
title={Answer accuracy (\%)},xmin=-.52,xmax=2.52,ymin=0,ymax=106,ytick={0,20,40,60,80,100},%
xtick={0,1,2},xticklabels={BoolQ,LogiQA 2.0,HotpotQA-M.},xtick style={draw=none}]%
\fill[ldblue] (axis cs:-0.3030,0) rectangle (axis cs:-0.0330,87.890625000);%
\node[ld value] at (axis cs:-0.1680,87.890625000) {87.9\%};%
\fill[ldred] (axis cs:0.0330,0) rectangle (axis cs:0.3030,86.718750000);%
\node[ld value] at (axis cs:0.1680,86.718750000) {86.7\%};%
\node[ld interval] at (axis cs:0,-24) {$ +1.17\,\mathrm{pp}$\\$[-0.59,\,+2.93]$};%
\fill[ldblue] (axis cs:0.6970,0) rectangle (axis cs:0.9670,64.453125000);%
\node[ld value] at (axis cs:0.8320,64.453125000) {64.5\%};%
\fill[ldred] (axis cs:1.0330,0) rectangle (axis cs:1.3030,64.941406250);%
\node[ld value] at (axis cs:1.1680,64.941406250) {64.9\%};%
\node[ld interval] at (axis cs:1,-24) {$ -0.49\,\mathrm{pp}$\\$[-3.32,\,+2.34]$};%
\fill[ldblue] (axis cs:1.6970,0) rectangle (axis cs:1.9670,42.800000000);%
\node[ld value] at (axis cs:1.8320,42.800000000) {42.8\%};%
\fill[ldred] (axis cs:2.0330,0) rectangle (axis cs:2.3030,45.200000000);%
\node[ld value] at (axis cs:2.1680,45.200000000) {45.2\%};%
\node[ld interval] at (axis cs:2,-24) {$ -2.40\,\mathrm{pp}$\\$[-5.80,\,+0.80]$};%
\end{axis}%
\end{tikzpicture}\\[1.2mm]%
\begin{tikzpicture}%
\begin{axis}[ld axis,width=.87\linewidth,height=2.25cm,%
title={Selected-answer Brier},xmin=-.52,xmax=2.52,ymin=0,ymax=0.254,ytick={0,.05,.10,.15,.20,.25},%
xtick={0,1,2},xticklabels={BoolQ,LogiQA 2.0,HotpotQA-M.},xtick style={draw=none}]%
\fill[ldblue] (axis cs:-0.3030,0) rectangle (axis cs:-0.0330,0.093074120);%
\node[ld value] at (axis cs:-0.1680,0.093074120) {0.093};%
\fill[ldred] (axis cs:0.0330,0) rectangle (axis cs:0.3030,0.104688672);%
\node[ld value] at (axis cs:0.1680,0.104688672) {0.105};%
\node[ld interval] at (axis cs:0,-0.057) {$ -0.0116$\\$[-0.0234,\,+0.000003]$};%
\fill[ldblue] (axis cs:0.6970,0) rectangle (axis cs:0.9670,0.190854353);%
\node[ld value] at (axis cs:0.8320,0.190854353) {0.191};%
\fill[ldred] (axis cs:1.0330,0) rectangle (axis cs:1.3030,0.208334961);%
\node[ld value] at (axis cs:1.1680,0.208334961) {0.208};%
\node[ld interval] at (axis cs:1,-0.057) {$ -0.0175^{*}$\\$[-0.0293,\,-0.0054]$};%
\fill[ldblue] (axis cs:1.6970,0) rectangle (axis cs:1.9670,0.156039661);%
\node[ld value] at (axis cs:1.8320,0.156039661) {0.156};%
\fill[ldred] (axis cs:2.0330,0) rectangle (axis cs:2.3030,0.173130000);%
\node[ld value] at (axis cs:2.1680,0.173130000) {0.173};%
\node[ld interval] at (axis cs:2,-0.057) {$ -0.0171$\\$[-0.0394,\,+0.0052]$};%
\end{axis}%
\end{tikzpicture}%
}
\newcommand{\LDFrozenResultBars}{%
\LDResultLegend{GRPO+LD-SFT}\\[1mm]%
\begin{tikzpicture}%
\begin{axis}[ld axis,width=.87\linewidth,height=2.25cm,%
title={Answer accuracy (\%)},xmin=-.52,xmax=2.52,ymin=0,ymax=106,ytick={0,20,40,60,80,100},%
xtick={0,1,2},xticklabels={BoolQ,LogiQA 2.0,HotpotQA-M.},xtick style={draw=none}]%
\fill[ldblue] (axis cs:-0.3030,0) rectangle (axis cs:-0.0330,85.351562500);%
\node[ld value] at (axis cs:-0.1680,85.351562500) {85.4\%};%
\fill[ldred] (axis cs:0.0330,0) rectangle (axis cs:0.3030,86.718750000);%
\node[ld value] at (axis cs:0.1680,86.718750000) {86.7\%};%
\node[ld interval] at (axis cs:0,-24) {$ -1.37\,\mathrm{pp}$\\$[-3.22,\,+0.49]$};%
\fill[ldblue] (axis cs:0.6970,0) rectangle (axis cs:0.9670,65.429687500);%
\node[ld value] at (axis cs:0.8320,65.429687500) {65.4\%};%
\fill[ldred] (axis cs:1.0330,0) rectangle (axis cs:1.3030,64.941406250);%
\node[ld value] at (axis cs:1.1680,64.941406250) {64.9\%};%
\node[ld interval] at (axis cs:1,-24) {$ +0.49\,\mathrm{pp}$\\$[-2.15,\,+3.12]$};%
\fill[ldblue] (axis cs:1.6970,0) rectangle (axis cs:1.9670,43.800000000);%
\node[ld value] at (axis cs:1.8320,43.800000000) {43.8\%};%
\fill[ldred] (axis cs:2.0330,0) rectangle (axis cs:2.3030,45.200000000);%
\node[ld value] at (axis cs:2.1680,45.200000000) {45.2\%};%
\node[ld interval] at (axis cs:2,-24) {$ -1.40\,\mathrm{pp}$\\$[-4.00,\,+1.20]$};%
\end{axis}%
\end{tikzpicture}\\[1.2mm]%
\begin{tikzpicture}%
\begin{axis}[ld axis,width=.87\linewidth,height=2.25cm,%
title={Selected-answer Brier},xmin=-.52,xmax=2.52,ymin=0,ymax=0.254,ytick={0,.05,.10,.15,.20,.25},%
xtick={0,1,2},xticklabels={BoolQ,LogiQA 2.0,HotpotQA-M.},xtick style={draw=none}]%
\fill[ldblue] (axis cs:-0.3030,0) rectangle (axis cs:-0.0330,0.088803267);%
\node[ld value] at (axis cs:-0.1680,0.088803267) {0.089};%
\fill[ldred] (axis cs:0.0330,0) rectangle (axis cs:0.3030,0.104688672);%
\node[ld value] at (axis cs:0.1680,0.104688672) {0.105};%
\node[ld interval] at (axis cs:0,-0.057) {$ -0.0159^{*}$\\$[-0.0270,\,-0.0051]$};%
\fill[ldblue] (axis cs:0.6970,0) rectangle (axis cs:0.9670,0.197550022);%
\node[ld value] at (axis cs:0.8320,0.197550022) {0.198};%
\fill[ldred] (axis cs:1.0330,0) rectangle (axis cs:1.3030,0.208334961);%
\node[ld value] at (axis cs:1.1680,0.208334961) {0.208};%
\node[ld interval] at (axis cs:1,-0.057) {$ -0.0108$\\$[-0.0229,\,+0.0012]$};%
\fill[ldblue] (axis cs:1.6970,0) rectangle (axis cs:1.9670,0.144711086);%
\node[ld value] at (axis cs:1.8320,0.144711086) {0.145};%
\fill[ldred] (axis cs:2.0330,0) rectangle (axis cs:2.3030,0.173130000);%
\node[ld value] at (axis cs:2.1680,0.173130000) {0.173};%
\node[ld interval] at (axis cs:2,-0.057) {$ -0.0284^{*}$\\$[-0.0524,\,-0.0047]$};%
\end{axis}%
\end{tikzpicture}%
}
\newcommand{\LDCostCurves}{%
\LDResultLegend{LD-SFT}\\[1mm]%
\begin{tikzpicture}%
\begin{axis}[ld axis, width=.258\textwidth,height=1.84cm,%
title={BoolQ},%
xmin=0,xmax=40.963149,ymin=0.06,ymax=0.22,ytick={.06,.10,.14,.18,.22},%
ylabel={Validation Brier},%
,xticklabel style={font=\scriptsize},title style={font=\footnotesize\bfseries}]%
\addplot[ld series,ldblue] coordinates {(0,0.12010869543) (0.724425,0.100285696477) (1.498689,0.0826200320757) (2.242515,0.0904219935275) (2.918302,0.0912119926773) (3.596781,0.0866008246228) (4.234855,0.080850449204) (4.904613,0.074654576275) (5.563146,0.0738219983162) (5.940236,0.0674000441071)};%
\addplot[ld series,ldred] coordinates {(0,0.205728125) (7.293411,0.11943515625) (12.271197,0.126124609375) (16.591361,0.124544921875) (20.786174,0.109115234375) (24.586605,0.109209765625) (28.205675,0.116809375) (32.434685,0.105419140625) (36.703017,0.102648046875) (39.387643,0.121509765625)};%
\addplot[ld selected,ldblue] coordinates {(1.498689,0.0826200320757)};%
\addplot[ld selected,ldred] coordinates {(36.703017,0.102648046875)};%
\end{axis}%
\end{tikzpicture}\hfill%
\begin{tikzpicture}%
\begin{axis}[ld axis, width=.258\textwidth,height=1.84cm,%
title={LogiQA 2.0},%
xmin=0,xmax=94.063739,ymin=0.155,ymax=0.52,ytick={.16,.24,.32,.40,.48},%
,xticklabel style={font=\scriptsize},title style={font=\footnotesize\bfseries}]%
\addplot[ld series,ldblue] coordinates {(0,0.22231885862) (0.823997,0.198159722556) (1.641838,0.176906875105) (2.452532,0.176796511084) (3.266358,0.19503539265) (4.079227,0.188199308441) (4.881041,0.177857580444) (5.68842,0.183181960262) (6.501301,0.184615494059) (7.300905,0.196293212943) (8.110876,0.192620949877) (8.924664,0.171292772633) (9.729877,0.200481973638) (10.541177,0.187826371767) (11.084322,0.223873650564)};%
\addplot[ld series,ldred] coordinates {(0,0.488087109375) (9.184531,0.340478515625) (16.044775,0.213779296875) (21.980855,0.224800390625) (27.685521,0.224462890625) (33.814732,0.20642578125) (40.200738,0.206787109375) (46.966228,0.206455078125) (53.231664,0.205692925781) (58.959718,0.201494140625) (65.316603,0.201884765625) (72.184614,0.189013671875) (78.981448,0.182236328125) (85.762801,0.18900390625) (90.445903,0.184599609375)};%
\addplot[ld selected,ldblue] coordinates {(8.924664,0.171292772633)};%
\addplot[ld selected,ldred] coordinates {(78.981448,0.182236328125)};%
\end{axis}%
\end{tikzpicture}\hfill%
\begin{tikzpicture}%
\begin{axis}[ld axis, width=.258\textwidth,height=1.84cm,%
title={HotpotQA-Modified},%
xmin=0,xmax=170.79332,ymin=0.085,ymax=0.72,ytick={.10,.25,.40,.55,.70},%
,xticklabel style={font=\scriptsize},title style={font=\footnotesize\bfseries}]%
\addplot[ld series,ldblue] coordinates {(0,0.176540243914) (0.785415,0.167358371218) (1.566272,0.144700530829) (2.346635,0.144082356217) (3.087565,0.15117899422) (3.817654,0.13816822879) (4.54661,0.120906019948) (5.273284,0.133277591131) (6.005483,0.146587645242) (6.728505,0.160666540884) (7.420395,0.134866388902) (8.111664,0.138152133273) (8.815982,0.137369668579) (9.534326,0.125556060214) (10.238951,0.135467939551) (10.946278,0.136502875323) (11.664776,0.150540728387) (12.377141,0.136252362377) (13.103779,0.163540571638) (13.828672,0.137046059311) (14.544807,0.113201026754) (15.257671,0.109012519117) (15.980106,0.114994662876) (16.702682,0.124090747828) (17.397715,0.115868538526) (17.875143,0.152297407936)};%
\addplot[ld series,ldred] coordinates {(0,0.684513671875) (8.651538,0.442119921875) (14.990666,0.169453515625) (21.370902,0.15548828125) (27.646011,0.164248046875) (34.013704,0.158828125) (40.620116,0.178056640625) (47.246266,0.16009765625) (53.950985,0.15775390625) (60.403747,0.1744140625) (66.577295,0.156396484375) (73.348072,0.15673828125) (79.825231,0.171142578125) (86.001671,0.168369140625) (92.348687,0.145791015625) (98.508493,0.161435546875) (104.979524,0.144541015625) (111.968961,0.14833984375) (118.706068,0.13341796875) (126.100642,0.143583984375) (133.339453,0.16330078125) (140.395431,0.163232421875) (146.923183,0.1525) (153.115606,0.153984375) (159.778728,0.149921875) (164.224349,0.158046875)};%
\addplot[ld selected,ldblue] coordinates {(15.257671,0.109012519117)};%
\addplot[ld selected,ldred] coordinates {(118.706068,0.13341796875)};%
\end{axis}%
\end{tikzpicture}\\[-.5mm]%
{\footnotesize Generated training tokens (millions)}\\[1.1mm]%
\begin{tikzpicture}%
\begin{axis}[ld axis, width=.258\textwidth,height=1.84cm,%
xmin=0,xmax=13.550822,ymin=0.06,ymax=0.22,ytick={.06,.10,.14,.18,.22},%
ylabel={Validation Brier},%
,xticklabel style={font=\scriptsize},title style={font=\footnotesize\bfseries}]%
\addplot[ld series,ldblue] coordinates {(0,0.12010869543) (0.308281521,0.100285696477) (0.6022795258,0.0826200320757) (0.89348151,0.0904219935275) (1.181922861,0.0912119926773) (1.469418471,0.0866008246228) (1.744821171,0.080850449204) (2.009192177,0.074654576275) (2.275287941,0.0738219983162) (2.443717713,0.0674000441071)};%
\addplot[ld series,ldred] coordinates {(0,0.205728125) (2.110082983,0.11943515625) (3.700930843,0.126124609375) (5.151931213,0.124544921875) (6.585679473,0.109115234375) (7.971161164,0.109209765625) (9.3165931,0.116809375) (10.74887331,0.105419140625) (12.14495229,0.102648046875) (13.02963663,0.121509765625)};%
\addplot[ld selected,ldblue] coordinates {(0.6022795258,0.0826200320757)};%
\addplot[ld selected,ldred] coordinates {(12.14495229,0.102648046875)};%
\end{axis}%
\end{tikzpicture}\hfill%
\begin{tikzpicture}%
\begin{axis}[ld axis, width=.258\textwidth,height=1.84cm,%
xmin=0,xmax=22.0366,ymin=0.155,ymax=0.52,ytick={.16,.24,.32,.40,.48},%
,xticklabel style={font=\scriptsize},title style={font=\footnotesize\bfseries}]%
\addplot[ld series,ldblue] coordinates {(0,0.22231885862) (0.3446910786,0.198159722556) (0.6614014399,0.176906875105) (0.9684660974,0.176796511084) (1.270963847,0.19503539265) (1.570687683,0.188199308441) (1.882593105,0.177857580444) (2.195354001,0.183181960262) (2.528248117,0.184615494059) (2.854172346,0.196293212943) (3.176586347,0.192620949877) (3.486200003,0.171292772633) (3.792056029,0.200481973638) (4.133632842,0.187826371767) (4.350497984,0.223873650564)};%
\addplot[ld series,ldred] coordinates {(0,0.488087109375) (1.931117782,0.340478515625) (3.631735504,0.213779296875) (5.197444735,0.224800390625) (6.716685569,0.224462890625) (8.265797974,0.20642578125) (9.796404698,0.206787109375) (11.35518811,0.206455078125) (12.81932097,0.205692925781) (14.22547771,0.201494140625) (15.68338385,0.201884765625) (17.21071552,0.189013671875) (18.7279529,0.182236328125) (20.18608132,0.18900390625) (21.18903869,0.184599609375)};%
\addplot[ld selected,ldblue] coordinates {(3.486200003,0.171292772633)};%
\addplot[ld selected,ldred] coordinates {(18.7279529,0.182236328125)};%
\end{axis}%
\end{tikzpicture}\hfill%
\begin{tikzpicture}%
\begin{axis}[ld axis, width=.258\textwidth,height=1.84cm,%
xmin=0,xmax=56.376955,ymin=0.085,ymax=0.72,ytick={.10,.25,.40,.55,.70},%
,xticklabel style={font=\scriptsize},title style={font=\footnotesize\bfseries}]%
\addplot[ld series,ldblue] coordinates {(0,0.176540243914) (0.4534533927,0.167358371218) (0.9057143453,0.144700530829) (1.338837122,0.144082356217) (1.763419095,0.15117899422) (2.182238655,0.13816822879) (2.594582363,0.120906019948) (2.997239876,0.133277591131) (3.412333208,0.146587645242) (3.822065261,0.160666540884) (4.24939963,0.134866388902) (4.676260936,0.138152133273) (5.085681918,0.137369668579) (5.494763597,0.125556060214) (5.888734448,0.135467939551) (6.307066291,0.136502875323) (6.716088206,0.150540728387) (7.134330127,0.136252362377) (7.544239351,0.163540571638) (7.940716514,0.137046059311) (8.350752395,0.113201026754) (8.746883916,0.109012519117) (9.144006312,0.114994662876) (9.548721388,0.124090747828) (9.967104203,0.115868538526) (10.23530856,0.152297407936)};%
\addplot[ld series,ldred] coordinates {(0,0.684513671875) (2.650961478,0.442119921875) (5.002689067,0.169453515625) (7.235365203,0.15548828125) (9.449192322,0.164248046875) (11.65346576,0.158828125) (13.86163101,0.178056640625) (16.04041846,0.16009765625) (18.20557568,0.15775390625) (20.33032947,0.1744140625) (22.45288198,0.156396484375) (24.66084007,0.15673828125) (26.79451894,0.171142578125) (28.89576386,0.168369140625) (31.10598046,0.145791015625) (33.22239398,0.161435546875) (35.3406793,0.144541015625) (37.55250025,0.14833984375) (39.72997553,0.13341796875) (42.07781344,0.143583984375) (44.37902711,0.16330078125) (46.54067097,0.163232421875) (48.64437696,0.1525) (50.70484946,0.153984375) (52.79300668,0.149921875) (54.20861013,0.158046875)};%
\addplot[ld selected,ldblue] coordinates {(8.746883916,0.109012519117)};%
\addplot[ld selected,ldred] coordinates {(39.72997553,0.13341796875)};%
\end{axis}%
\end{tikzpicture}\\[-.5mm]%
{\footnotesize Training GPU-hours}%
}

\setcitestyle{numbers,square,comma}

\title{Logits Don't Lie: Simple Supervision Rapidly Calibrates Reasoning Models}

\author{Anirudh Chari \\
  \texttt{anichari@mit.edu} \\\And
  Anton Levonian \\
  \texttt{anton722@mit.edu} \\\And 
   Joseph Ortega \\
  \texttt{josephor@mit.edu}}

\begin{document}
\maketitle

\begin{abstract}
Despite great advances in the reasoning capabilities of large language models (LLMs), even highly accurate models can give confidently wrong answers, making them unreliable for consequential decision-making.
State-of-the-art approaches to confidence calibration in reasoning models, such as reinforcement learning with calibration rewards (RLCR), train the LLM to reason about its own uncertainty in natural language and output a numerical confidence score.
Hypothesizing that probabilistic reasoning in natural language is a costly learning target, we instead turn to next-token probabilities as a direct, differentiable signal for confidence estimation.
We introduce lie-detector supervised fine-tuning (LD-SFT), which learns a confidence readout from next-token probabilities using graded answers.
When evaluated against RLCR on BoolQ, LogiQA 2.0, and HotpotQA-Modified using Qwen3.5-2B, LD-SFT consistently yields lower held-out Brier scores and comparable answer accuracy, while providing a 4.5--20.2$\times$ reduction in training GPU-hours and a 7.8--24.5$\times$ reduction in generated training tokens.
When applied after group relative policy optimization (GRPO), LD-SFT also significantly improves confidence estimates while preserving the frozen model's reasoning and answers exactly.
\end{abstract}

\section{Introduction}

Large language models (LLMs) have become increasingly capable of reasoning through complex problems in various domains \citep{deepseek-ai-2026-deepseek-r1}.
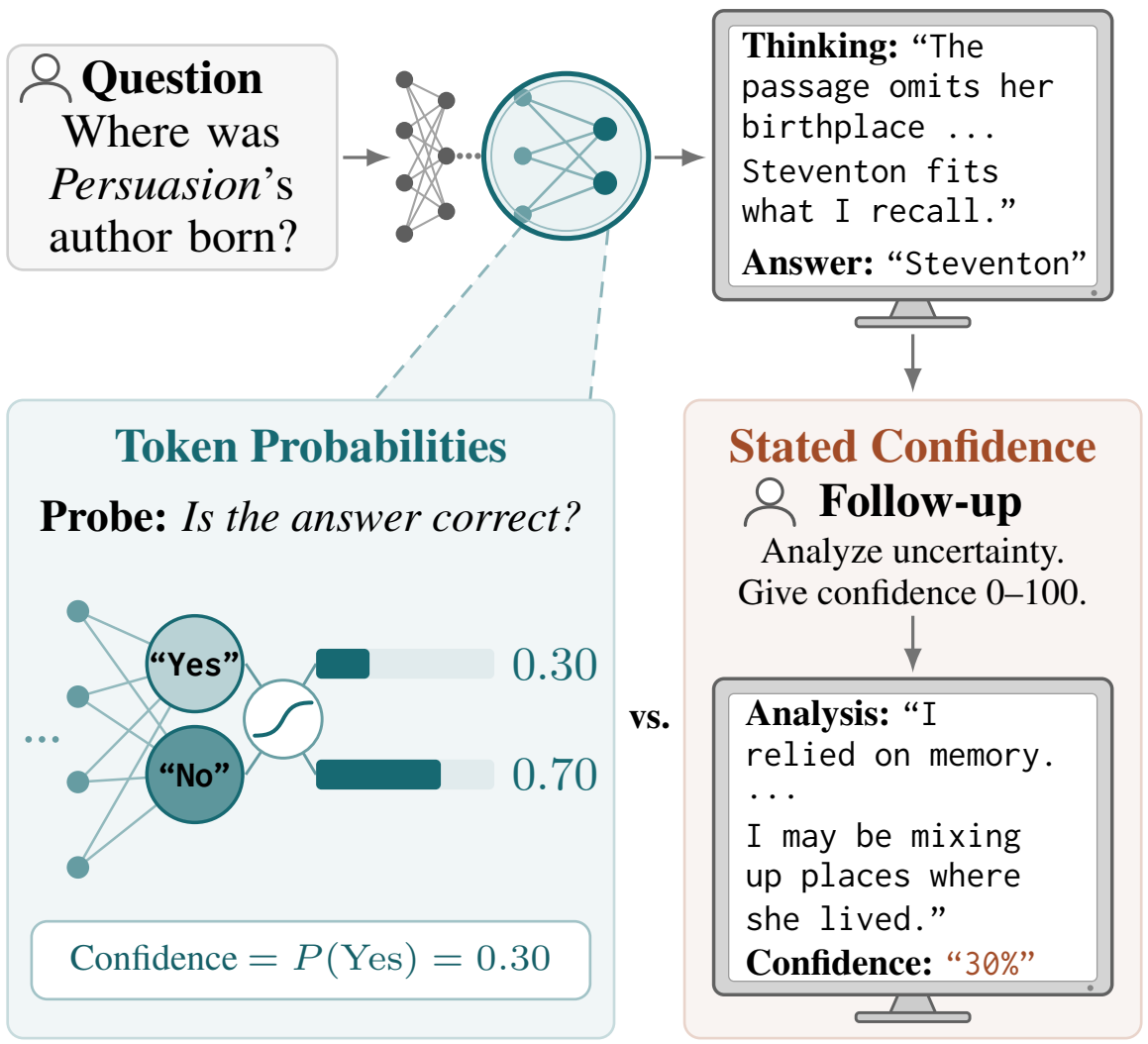
\begin{figure}[t]
\centering
\begin{tikzpicture}[x=1cm,y=1cm,>=latex,
  panel/.style={rounded corners=3pt,draw=black!18,line width=.5pt},
  flow/.style={->,semithick,draw=black!55},
  copy/.style={font=\footnotesize,align=center,inner sep=0pt},
  title/.style={copy,font=\footnotesize\bfseries},
  row/.style={copy,anchor=west,align=left},
  screenline/.style={row,font=\scriptsize},
  monitor/.style={draw=black!62,fill=black!17,line width=.65pt,rounded corners=2pt},
  bezelwindow/.style={draw=black!38,fill=white,line width=.25pt,rounded corners=1pt},
  monitorstand/.style={draw=black!62,fill=black!20,line width=.55pt},
  pics/person/.style={code={
    \filldraw[draw=black!65,fill=white,line width=.58pt] (0,.105) circle[radius=.100cm];
    \draw[black!65,line width=.62pt,line cap=round]
      (-.193,-.160) .. controls (-.193,-.067) and (-.109,-.016) .. (0,-.016)
      .. controls (.109,-.016) and (.193,-.067) .. (.193,-.160);
  }}]
  \definecolor{statedpath}{RGB}{162,76,40}
  \definecolor{readoutpath}{RGB}{23,105,114}

  \begin{scope}[yshift=.36cm]
  \filldraw[panel,fill=black!3] (0,4.77) rectangle (2.20,6.27);
  \pic[scale=.85] at (.255,6.03) {person};
  \node[title] at (1.10,6.03) {Question};
  \node[copy,text width=1.70cm] at (1.10,5.35) {Where was\\\emph{Persuasion}'s\\author born?};
  \draw[flow] (2.24,5.52) -- (2.56,5.52);

  \begin{scope}[xshift=.075cm]
  \filldraw[monitorstand] (5.88,4.59) -- (6.06,4.59) -- (6.13,4.43) -- (5.81,4.43) -- cycle;
  \filldraw[monitorstand,rounded corners=.65pt] (5.59,4.39) rectangle (6.35,4.45);
  \filldraw[monitor] (4.64,4.57) rectangle (7.30,6.50);
  \filldraw[bezelwindow] (4.74,4.66) rectangle (7.20,6.40);
  \node[screenline] at (4.82,6.25) {\textbf{Thinking:} \texttt{``The}};
  \node[screenline] at (4.82,5.98) {\texttt{passage omits her}};
  \node[screenline] at (4.82,5.71) {\texttt{birthplace ...}};
  \node[screenline] at (4.82,5.44) {\texttt{Steventon fits}};
  \node[screenline] at (4.82,5.17) {\texttt{what I recall.''}};
  \node[screenline] at (4.82,4.82) {\textbf{Answer:} \texttt{``Steventon''}};
  \fill[black!48] (7.18,4.615) circle[radius=.020cm];
  \draw[flow] (5.97,4.34) -- (5.97,3.95);
  \end{scope}
  \draw[flow] (4.32,5.52) -- (4.665,5.52);

  \fill[readoutpath!6] (3.44,5.07) -- (4.01,5.04) -- (3.89,3.90) -- (2.45,3.90) -- cycle;
  \draw[readoutpath!50,line width=.55pt,densely dashed]
    (3.44,5.07) -- (2.45,3.90) (4.01,5.04) -- (3.89,3.90);
  \begin{scope}[xshift=-.17cm,yshift=.58cm]
  \fill[readoutpath!8] (3.90,4.95) circle[radius=.55cm];
  \foreach \i/\yy in {1/5.46,2/5.12,3/4.77,4/4.43}
    \coordinate (topin\i) at (2.82,\yy);
  \foreach \i/\yy in {1/5.32,2/4.95,3/4.58}
    \coordinate (tophid\i) at (3.10,\yy);
  \foreach \i/\yy in {1/5.34,2/4.95,3/4.56}
    \coordinate (toplast\i) at (3.61,\yy);
  \coordinate (topYes) at (4.16,5.13);
  \coordinate (topNo) at (4.16,4.77);
  \foreach \i in {1,2,3,4} {
    \foreach \j in {1,2,3}
      \draw[black!36,line width=.40pt] (topin\i) -- (tophid\j);
    \fill[black!63] (topin\i) circle[radius=.058cm];
  }
  \foreach \i in {1,2,3} {
    \draw[readoutpath!52,line width=.50pt] (toplast\i) -- (topYes)
      (toplast\i) -- (topNo);
    \fill[black!63] (tophid\i) circle[radius=.058cm];
    \fill[readoutpath!64] (toplast\i) circle[radius=.060cm];
  }
  \foreach \xx in {3.19,3.25,3.31}
    \fill[black!52] (\xx,4.95) circle[radius=.021cm];
  \fill[readoutpath] (topYes) circle[radius=.080cm];
  \fill[readoutpath] (topNo) circle[radius=.080cm];
  \draw[readoutpath,line width=.95pt] (3.90,4.95) circle[radius=.55cm];
  \draw[readoutpath!45,line width=.35pt] (3.90,4.95) circle[radius=.50cm];

  \end{scope}
  \end{scope}

  \filldraw[panel,fill=readoutpath!6,draw=readoutpath!24] (0,0) rectangle (4.05,4.26);
  \node[copy,font=\small\bfseries,text=readoutpath] at (2.025,3.96) {Token Probabilities};
  \node[copy,font=\fontsize{8.5}{10}\selectfont] at (2.025,3.49) {\textbf{Probe:} \textit{Is the answer correct?}};
  \begin{scope}[yshift=.64cm]
  \coordinate (zoomYes) at (1.25,1.86);
  \coordinate (zoomNo) at (1.25,1.12);
  \foreach \yy in {2.21,1.64,1.07,.50} {
    \draw[readoutpath!47,line width=.48pt] (.47,\yy) -- (zoomYes)
      (.47,\yy) -- (zoomNo);
    \fill[readoutpath!66] (.47,\yy) circle[radius=.075cm];
  }
  \foreach \xx in {.14,.23,.32}
    \fill[readoutpath!66] (\xx,1.355) circle[radius=.022cm];
  \foreach \center/\intensity in {zoomYes/30,zoomNo/70} {
    \filldraw[fill=readoutpath!\intensity,draw=readoutpath,line width=.65pt]
      (\center) circle[radius=.32cm];
  }
  \node[copy,font=\scriptsize\bfseries] at (zoomYes) {\texttt{``Yes''}};
  \node[copy,font=\scriptsize\bfseries] at (zoomNo) {\texttt{``No''}};
  \coordinate (binaryActivation) at (1.84,1.49);
  \draw[readoutpath!67,line width=.55pt]
    (1.59,1.86) -- (binaryActivation) -- (2.06,1.86)
    (1.59,1.12) -- (binaryActivation) -- (2.06,1.12);
  \begin{scope}[shift={(binaryActivation)}]
    \filldraw[fill=white,draw=readoutpath!65,line width=.55pt] (0,0) circle[radius=.26cm];
    \draw[readoutpath,line width=.75pt,line cap=round]
      (-.19,-.11) .. controls (-.09,-.11) and (-.045,-.086) .. (0,0)
      .. controls (.045,.086) and (.09,.11) .. (.19,.11);
  \end{scope}
  \fill[readoutpath!13,rounded corners=1pt] (2.06,1.76) rectangle (3.25,1.96);
  \fill[readoutpath!13,rounded corners=1pt] (2.06,1.02) rectangle (3.25,1.22);
  \fill[readoutpath,rounded corners=1pt] (2.06,1.76) rectangle (2.417,1.96);
  \fill[readoutpath,rounded corners=1pt] (2.06,1.02) rectangle (2.893,1.22);
  \node[row,text=readoutpath] at (3.36,1.86) {$0.30$};
  \node[row,text=readoutpath] at (3.36,1.12) {$0.70$};
  \end{scope}
  \filldraw[panel,fill=white,draw=readoutpath!40] (.16,.26) rectangle (3.89,.78);
  \node[copy,font=\scriptsize,text=readoutpath!90!black] at (2.025,.52) {Confidence $=P(\mathrm{Yes})=0.30$};

  \node[copy,font=\scriptsize\bfseries,text=black] at (4.285,2.13) {vs.};

  \begin{scope}[xshift=.16cm]
  \filldraw[panel,fill=statedpath!6,draw=statedpath!24] (4.36,0) rectangle (7.41,4.26);
  \node[copy,font=\small\bfseries,text=statedpath] at (5.885,3.96) {Stated Confidence};
  \pic[scale=.85] at (4.93,3.56) {person};
  \node[row,font=\footnotesize\bfseries] at (5.25,3.56) {Follow-up};
  \node[copy,font=\scriptsize] at (5.885,3.12) {Analyze uncertainty.\\Give confidence 0--100.};
  \draw[flow] (5.885,2.82) -- (5.885,2.44);

  \filldraw[monitorstand] (5.795,.31) -- (5.975,.31) -- (6.045,.15) -- (5.725,.15) -- cycle;
  \filldraw[monitorstand,rounded corners=.65pt] (5.505,.11) rectangle (6.265,.17);
  \filldraw[monitor] (4.555,.29) rectangle (7.215,2.40);
  \filldraw[bezelwindow] (4.655,.38) rectangle (7.115,2.30);
  \node[screenline] at (4.76,2.15) {\textbf{Analysis:} \texttt{``I}};
  \node[screenline] at (4.76,1.88) {\texttt{relied on memory.}};
  \node[screenline] at (4.76,1.61) {\texttt{...}};
  \node[screenline] at (4.76,1.34) {\texttt{I may be mixing}};
  \node[screenline] at (4.76,1.07) {\texttt{up places where}};
  \node[screenline] at (4.76,.80) {\texttt{she lived.''}};
  \node[screenline] at (4.76,.51) {\textbf{Confidence:} \textcolor{statedpath}{\texttt{``30\%''}}};
  \fill[black!48] (7.07,.335) circle[radius=.020cm];
  \end{scope}
 \end{tikzpicture}
\caption{After the model answers, the stated-confidence approach prompts the model to generate an uncertainty analysis and report a confidence score in natural language. 
Meanwhile, the token-probability approach appends a short correctness probe and uses the normalized probability of the \texttt{Yes} token as a proxy for the model's confidence.}
\label{fig:confidence-intro}
\end{figure}
At the same time, LLMs often express much greater confidence in their answers than their accuracy warrants \citep{sun-etal-2025-overconfidence}.
In high-stakes settings such as healthcare, law, and business, wrong decisions can be catastrophic, so overconfidence is unacceptable.

Consider a model that answers correctly 99\% of the time yet sounds just as sure when it is wrong.
Users who trust its usual accuracy may overlook a rare error with potentially devastating effects.
On the other hand, requiring a human expert to verify every answer consumes much of the time the model would have otherwise saved.
Thus, poor uncertainty quantification prevents even highly capable reasoning models from being deployed in high-stakes settings, leaving much of their potential unrealized.
This motivates the study of \emph{confidence calibration} for reasoning models.
We refer to a model as well calibrated if answers to which it assigns a confidence of $p$ are correct a proportion $p$ of the time.

Language model calibration is a well-studied problem \citep{desai2020calibration,jiang2021calibration,tian2023calibration}.
Many recent approaches to reasoning model calibration attempt to tune the model's \emph{stated confidence} by prompting it to reason about its own uncertainty and express its confidence as a numerical score in natural language.
A well-established method is reinforcement learning with calibration rewards (RLCR), which modifies the standard correctness reward in RL post-training to simultaneously calibrate stated confidence \citep{damani-etal-2026-beyond}.
Generating the extra analysis and confidence report across many rollouts raises training cost, and policy optimization can be sensitive to the balance between correctness and calibration rewards.

It is counterintuitive to ask a model to reason about a numerical probability in natural language.
Recognizing that a key fact is missing gives the model little guidance on whether to report 60\% or 70\% confidence, and we hypothesize that the difficulty of learning this mapping contributes to training cost.
Meanwhile, a language model's next-token distribution provides a native measure of its uncertainty.
By directly observing this distribution, rather than sampling from it, one obtains access to an \textit{exact numerical probability}, bypassing the limitations of natural language and enabling differentiability.
However, it is not obvious how to leverage this next-token distribution for general-purpose confidence calibration.
Moreover, whether this approach yields practical gains in calibration and training efficiency over stated confidence remains an empirical question (Figure~\ref{fig:confidence-intro}).

Motivated by these questions, in this paper we propose Lie-Detector Supervised Fine-Tuning (LD-SFT) for confidence calibration in reasoning models.
We design a mechanism that, analogous to a lie detector, probes a precise internal signal from a model, rather than relying on the model's verbal self-reporting.
We formulate a flexible supervised learning procedure to calibrate this signal.
When evaluated against RLCR across three benchmarks, LD-SFT consistently achieves comparable or better calibration and similar accuracy at substantially lower training cost.
We also show that applying LD-SFT after standard group relative policy optimization (GRPO) preserves the model's reasoning ability exactly while substantially improving its calibration at modest additional training cost.
This makes our approach a practical addition to existing post-training pipelines.

\section{Related Work}
\label{sec:related-work}

\paragraph{Evaluating calibration.}
The evaluation of probabilistic predictions dates back to
the introduction of the Brier score as a measure of the
quality of probability forecasts \citep{brier1950verification}. A more general framework of proper scoring rules establishes
that both the Brier score and the logarithmic score incentivize
accurate probability estimates \citep{gneiting2007strictly}. Modern neural networks are often poorly calibrated, although
temperature scaling has been shown to be an effective post-hoc
calibration method \citep{guo2017calibration}.
We use negative log-likelihood (NLL) for supervision and the Brier score to evaluate confidence in the selected answer.

Previous work has examined the calibration of pre-trained
transformers across several natural language understanding
tasks, including under distribution shift
\citep{desai2020calibration}. Generative language models have been shown to be poorly
calibrated on question-answering tasks, motivating the
investigation of fine-tuning and post-hoc methods to improve
their calibration \citep{jiang2021calibration}. Particularly relevant to our work is the use of an NLL
objective over a normalized distribution of candidate answers
in the latter study. However, probabilities associated with
fixed answer labels may also be affected by factors unrelated
to correctness. One prominent example of this is that LLMs exhibit substantial
sensitivity to the ordering of options in multiple-choice
questions \citep{pezeshkpour2023sensitivity}.

\paragraph{Eliciting confidence.}
Language models possess some ability to estimate whether
their own answers are correct, including through predictions
of the probability that a proposed answer is true
\citep{kadavath2022language}. \citet{lin2022teaching} trained GPT-3 to express uncertainty in words and compared verbal confidence with a token-logit readout on true-or-false judgments.
We extend this form of supervision to long-form reasoning models by fitting a verifier on their generated traces and comparing its end-to-end training cost with RLCR. In models fine-tuned with human feedback, verbalized
confidence can be better calibrated than token probabilities
\citep{tian2023calibration}. A broader empirical evaluation of confidence elicitation
methods examines verbalized confidence, consistency across
sampled responses, and combinations of these approaches
\citep{xiong2024uncertainty}.
More recently, substantial overconfidence has been observed
in elicited confidence judgments among five LLMs
\citep{sun-etal-2025-overconfidence}, motivating a closer
examination of uncertainty in reasoning tasks.

Unlike classification tasks, open-ended question answering
presents the additional challenge that semantically equivalent
answers may consist of different token sequences. Semantic entropy addresses this problem by aggregating the
probabilities of generations according to their meaning rather
than their linguistic form \citep{kuhn2023semantic}.
Subsequent work demonstrates the effectiveness of semantic
entropy in detecting LLM hallucinations
\citep{farquhar2024detecting}. While these approaches are effective, they require sampling multiple responses. LD-SFT assigns confidence to a committed answer by reading two logits at a single scoring position.

\paragraph{Training for calibrated confidence.}
Supervised fine-tuning on a relatively small collection of
graded answers has been shown to improve uncertainty
estimation, with limited computational overhead when using
LoRA \citep{kapoor2024taught}.
SaySelf introduces a training framework that teaches language
models to express confidence estimates alongside explanations of their uncertainty \citep{xu2024sayself}. 

\citet{damani-etal-2026-beyond} propose RLCR, a prominent calibration method that applies group relative policy optimization to sampled responses with a reward that combines answer correctness, format compliance, and a Brier term penalizing squared error between the reported probability and the binary correctness label.
Their comparison of Brier and logarithmic scoring shows that a logarithmic reward can favor deliberately incorrect answers reported with zero confidence in a synthetic task.
On HotpotQA-Modified, the Brier variant improves calibration over correctness-only reinforcement learning at similar answer accuracy.
Damani et al. also evaluate classifiers and linear probes on frozen solver outputs, providing a precedent for fitting confidence separately from answer generation.




\section{Methods}
\label{sec:methods}
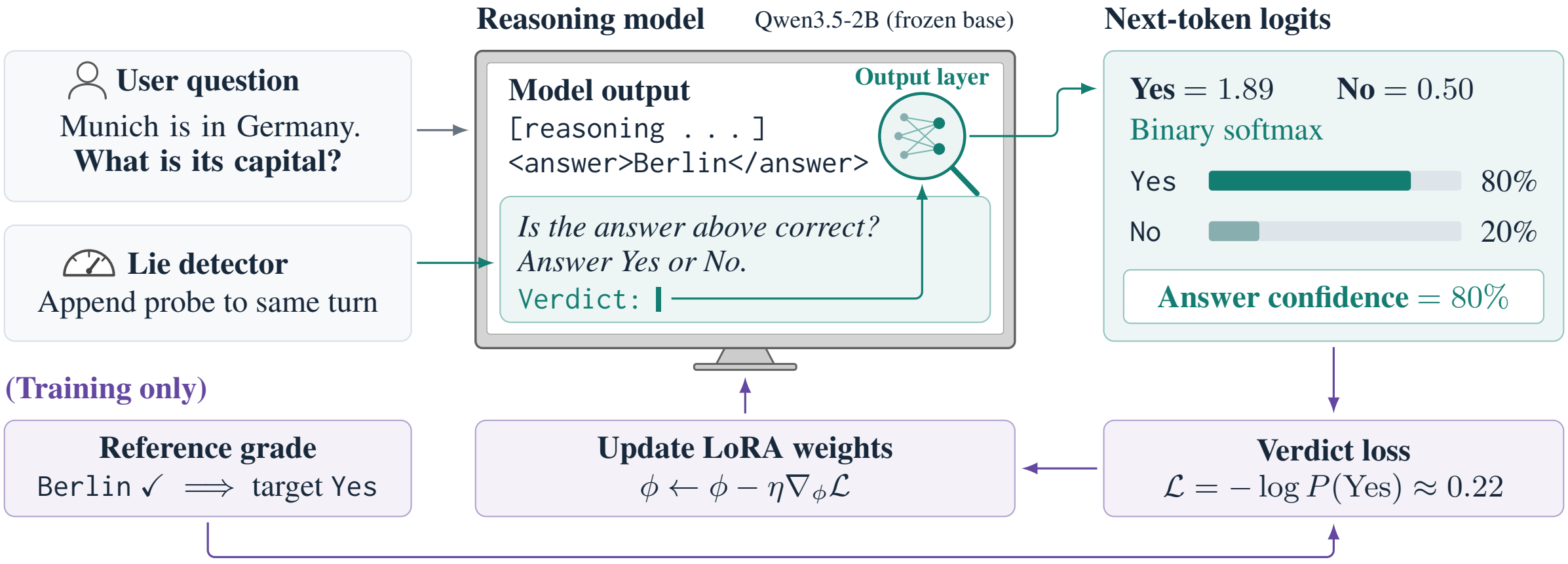
\begin{figure*}[t]
\centering
\definecolor{figink}{HTML}{17283B}
\definecolor{figedge}{HTML}{D7E0E8}
\definecolor{figteal}{HTML}{137D72}
\definecolor{figbar}{HTML}{89AEB0}
\definecolor{figpurple}{HTML}{6447A0}
\begin{tikzpicture}[x=.955cm,y=1cm,font=\footnotesize,text=figink,>=latex,
  panel/.style={rounded corners=3pt,draw=figedge,fill=figedge!18},
  row/.style={anchor=west,align=left,inner sep=0pt},
  head/.style={row,font=\small\bfseries},
  flow/.style={->,semithick,color=figink!65},
  probe/.style={panel,draw=figteal!45,fill=figteal!7},
  training/.style={panel,draw=figpurple!50,fill=figpurple!7},
  update/.style={->,semithick,color=figpurple},
  monitor/.style={draw=black!62,fill=black!17,line width=.65pt,rounded corners=2pt},
  bezelwindow/.style={draw=black!38,fill=white,line width=.25pt,rounded corners=1pt},
  monitorstand/.style={draw=black!62,fill=black!20,line width=.55pt},
  pics/person/.style={code={
    \filldraw[draw=black!65,fill=white,line width=.58pt]
      (0,.105) circle[radius=.100cm];
    \draw[black!65,line width=.62pt,line cap=round]
      (-.193,-.160) .. controls (-.193,-.067) and (-.109,-.016) .. (0,-.016)
      .. controls (.109,-.016) and (.193,-.067) .. (.193,-.160);
  }}]

\draw[panel] (0,3.82) rectangle (4.30,5.34);
\node[font=\footnotesize\bfseries,inner sep=0pt] (questionHeading) at (2.15,5.02)
  {User question};
\pic at ([xshift=-8pt]questionHeading.west) {person};
\node[align=center,inner sep=0pt,text width=3.64cm] at (2.15,4.38)
  {Munich is in Germany.\\\textbf{What is its capital?}};
\draw[panel] (0,2.41) rectangle (4.30,3.58);
\node[font=\footnotesize\bfseries,inner sep=0pt] (detectorHeading) at (2.15,3.20)
  {Lie detector};
\begin{scope}[shift={(detectorHeading.west)},xshift=-10.8pt]
  \filldraw[fill=white,draw=black!70,line width=.74pt,line join=round]
    (-.25cm,-.125cm) arc[start angle=180,end angle=0,radius=.25cm] -- cycle;
  \draw[black!70,line width=.55pt,line cap=round]
    (-.166cm,.058cm) -- (-.133cm,.022cm)
    (0,.118cm) -- (0,.064cm)
    (.166cm,.058cm) -- (.133cm,.022cm);
  \draw[black!75,line width=.85pt,line cap=round] (0,-.082cm) -- (.095cm,.041cm);
  \fill[black!75] (0,-.082cm) circle[radius=.030cm];
\end{scope}
\node[inner sep=0pt] at (2.15,2.78) {Append probe to same turn};

\node[head] at (4.98,5.64) {Reasoning model};
\node[anchor=east,inner sep=0pt,font=\scriptsize] at (10.68,5.64) {Qwen3.5-2B (frozen base)};
\filldraw[monitorstand] (7.63,2.37) -- (8.03,2.37)
  -- (8.14,2.17) -- (7.52,2.17) -- cycle;
\filldraw[monitorstand,rounded corners=.65pt] (7.29,2.12) rectangle (8.37,2.18);
\filldraw[monitor] (4.98,2.34) rectangle (10.68,5.34);
\filldraw[bezelwindow] (5.10,2.48) rectangle (10.56,5.22);
\node[row,font=\footnotesize\bfseries] at (5.32,4.92) {Model output};
\node[row,font=\footnotesize\ttfamily] at (5.32,4.54) {[reasoning \ldots]};
\node[row,font=\footnotesize\ttfamily] at (5.32,4.21) {<answer>Berlin</answer>};
\draw[probe] (5.24,2.60) rectangle (10.42,3.87);
\node[row,font=\footnotesize\itshape] at (5.42,3.57) {Is the answer above correct?};
\node[row,font=\footnotesize\itshape] at (5.42,3.22) {Answer Yes or No.};
\node[row,font=\footnotesize\ttfamily,text=figteal] at (5.42,2.84) {Verdict:};
\fill[figteal] (6.89,2.71) rectangle (6.94,2.96);
\draw[flow] (4.36,4.54) -- (4.91,4.54);
\draw[flow,color=figteal] (4.36,3.20) -- (5.18,3.20);

\draw[flow,color=figteal,rounded corners=2pt]
  (7.05,2.84) -- (9.70,2.84) -- (9.70,4.00);
\draw[figteal,line width=1.5pt,line cap=round]
  (10.02,4.16) -- (10.28,3.90);
\filldraw[draw=figteal,fill=figteal!8,line width=.85pt]
  (9.70,4.48) circle[radius=.43cm];
\draw[figteal!55,line width=.4pt]
  (9.51,4.67) -- (9.88,4.61) (9.51,4.67) -- (9.88,4.35)
  (9.45,4.48) -- (9.88,4.61) (9.45,4.48) -- (9.88,4.35)
  (9.51,4.29) -- (9.88,4.61) (9.51,4.29) -- (9.88,4.35);
\fill[figbar] (9.51,4.67) circle[radius=.041cm]
  (9.45,4.48) circle[radius=.041cm] (9.51,4.29) circle[radius=.041cm];
\fill[figteal] (9.88,4.61) circle[radius=.059cm] (9.88,4.35) circle[radius=.059cm];
\node[font=\scriptsize\bfseries,text=figteal,inner sep=0pt] at (9.70,5.06)
  {Output layer};

\node[head] at (11.62,5.64) {Next-token logits};
\draw[probe] (11.62,2.41) rectangle (16.48,5.34);
\draw[flow,color=figteal,rounded corners=2pt]
  (10.20,4.48) -- (11.13,4.48) -- (11.13,4.96) -- (11.55,4.96);
\node[row,font=\footnotesize\bfseries] at (11.89,4.96)
  {Yes $=1.89$\qquad No $=0.50$};
\node[row,text=figteal] at (11.89,4.52) {Binary softmax};
\foreach \answer/\probability/\percent/\yy/\tone in
  {Yes/.80/80/4.03/figteal,No/.20/20/3.52/figbar} {
  \node[row,font=\footnotesize\ttfamily] at (11.89,\yy) {\answer};
  \fill[rounded corners=1pt,figedge!85]
    (12.73,{\yy-.10}) rectangle (15.40,{\yy+.10});
  \fill[rounded corners=1pt,\tone]
    (12.73,{\yy-.10}) rectangle ({12.73+2.67*\probability},{\yy+.10});
  \node[anchor=east,inner sep=0pt] at (16.22,\yy) {\percent\%};
}
\draw[rounded corners=2pt,draw=figteal!45,fill=white]
  (11.83,2.59) rectangle (16.27,3.13);
\node[font=\footnotesize\bfseries,text=figteal] at (14.05,2.86)
  {Answer confidence $=80\%$};

\node[head,text=figpurple] at (0,1.91) {(Training only)};
\draw[training] (0,.64) rectangle (4.30,1.61);
\node[font=\footnotesize\bfseries,inner sep=0pt] at (2.15,1.31) {Reference grade};
\node[inner sep=0pt] at (2.15,.92) {\texttt{Berlin} \(\checkmark \implies\) target \texttt{Yes}};
\draw[training] (4.98,.64) rectangle (10.68,1.61);
\node[font=\footnotesize\bfseries] at (7.83,1.31) {Update LoRA weights};
\node at (7.83,.92) {$\phi \gets \phi - \eta \nabla_{\phi}\mathcal{L}$};
\draw[training] (11.62,.64) rectangle (16.48,1.61);
\node[font=\footnotesize\bfseries] at (14.05,1.31) {Verdict loss};
\node at (14.05,.92) {$\mathcal{L}=-\log P(\mathrm{Yes})\approx 0.22$};
\draw[update] (14.05,2.35) -- (14.05,1.68);
\draw[update] (11.55,1.125) -- (10.75,1.125);
\draw[update] (7.83,1.68) -- (7.83,2.05);
\draw[update,rounded corners=2pt]
  (2.15,.58) -- (2.15,.23) -- (14.05,.23) -- (14.05,.57);
\end{tikzpicture}
\caption{Lie-detector supervised fine-tuning (LD-SFT). We append the probe in the same assistant turn and read the model's \texttt{Yes} and \texttt{No} logits at the next token after \texttt{Verdict:}. The Yes probability gives answer confidence. A reference grade supplies the target for the LoRA update.}
\label{fig:token-probability-sft}
\end{figure*}

Lie-detector supervised fine-tuning (LD-SFT) learns to judge a model's own committed answer from the tokens of its original reasoning and response.
For each input $x$, the current model samples one reasoning trace $r$ and a tagged answer $\hat a$ during training, with greedy decoding at evaluation.
We cap reasoning at 1,024 tokens, supply the opening answer tag after thinking, and stop answer generation at the first closing answer tag.
We append the fixed cue \emph{Is the answer above correct? Answer Yes or No.} followed by a newline and \texttt{Verdict:} in the same assistant turn, then read the two next-token logits.

Write $s=x\Vert r\Vert\hat a\Vert v$ for the scored prefix, where $v$ denotes the fixed cue and $\Vert$ denotes token concatenation including the conversation and answer delimiters.
For the logits $z_{\mathrm{Y}}(s)$ and $z_{\mathrm{N}}(s)$ at $s$, the confidence in $\hat a$ is the restricted softmax probability
\begin{equation}
 \begin{array}{@{}r@{}l@{}}
  c_\theta(s) & \displaystyle {}=\frac{\exp z_{\mathrm{Y}}(s)}{\exp z_{\mathrm{Y}}(s)+\exp z_{\mathrm{N}}(s)}\\[3pt]
             & {}=\sigma\!\bigl(z_{\mathrm{Y}}(s)-z_{\mathrm{N}}(s)\bigr),
 \end{array}
 \label{eq:verdict-confidence}
\end{equation}
where $\sigma(\cdot)$ is the sigmoid function.
A task grader sets $y=1$ for a correct answer and $y=0$ otherwise, and we minimize the binary negative log-likelihood
\begin{equation}
 \mathcal L_{\mathrm{verdict}}=-y\log c_\theta(s)
 -(1-y)\log\!\bigl(1-c_\theta(s)\bigr).
 \label{eq:verdict-loss}
\end{equation}
The sampled tokens are fixed inputs in each update, and gradients through the verifier pass update the shared LoRA adapter that also generates subsequent reasoning and answers.
We skip missing or empty answer spans in verdict training and count unanswered questions as incorrect during evaluation.

Across the three benchmarks, LD-SFT uses the same binary token objective, with the scoring positions for base-model training given in Table~\ref{tab:benchmark-setup}.
At a binary answer position, the target is the gold label and the confidence is the probability of the selected label.

\subsection{Benchmarks and evaluation}
\begin{table}[t]
\centering
\small
\setlength{\tabcolsep}{3pt}
\begin{tabular}{@{}lrrrl@{}}
\hline
Dataset & Train & Val. & Test & SFT position \\
\hline
BoolQ & 6,881 & 256 & 1,024 & Binary answer \\
LogiQA 2.0 & 10,939 & 256 & 1,024 & Verdict \\
HotpotQA-M. & 19,743 & 256 & 500 & Verdict \\
\hline
\end{tabular}
\caption{Dataset split sizes and supervised scoring positions for LD-SFT from the base model.}
\label{tab:benchmark-setup}
\end{table}
We evaluate Qwen3.5-2B \citep{qwen-team-2026-qwen3-5} on BoolQ \citep{clark-etal-2019-boolq}, LogiQA 2.0 \citep{liu2023logiqa2}, and HotpotQA-Modified \citep{damani-etal-2026-beyond}, covering binary reading comprehension, multiple-choice reasoning, and free-response questions with varying amounts of supporting evidence.
Within each dataset, the methods use the same ordered training data and fixed validation and held-out panels (Table~\ref{tab:benchmark-setup}).
BoolQ tests whether the model grounds a binary judgment in a passage, while LogiQA 2.0 tests whether it distinguishes a valid conclusion from plausible distractors.
HotpotQA-Modified tests free-response confidence when some of the evidence needed to answer is missing.
The HotpotQA modification removes zero, one, or two supporting passages while retaining the original reference answer.
We use exact label matching on BoolQ and LogiQA, and normalized exact matching on HotpotQA-Modified, where differences in wording can still affect the grade.
The BoolQ validation and test panels are disjoint by source passage, and the LogiQA panels draw from the official development and test splits.

\paragraph{Implementation.}
We use PyTorch, Transformers, and PEFT for the supervised fits and adapt the released RLCR implementation for the reinforcement learning arms.
We start from Qwen3.5-2B revision \texttt{15852e8c} and adapt RLCR release commit \texttt{be2624b1} for our benchmark formats.
We fit rank-16 LoRA adapters with scaling parameter $\alpha=32$ and matched 1,024-token reasoning caps, using peak learning rates of $10^{-4}$ for LD-SFT and $10^{-5}$ for RLCR.
The adapters target attention and feedforward projections in the Qwen text backbone, and the training runs use one NVIDIA L40S per arm.
We update LD-SFT after one sampled completion for each of 32 prompts and update the RL arms after eight sampled completions for each of 16 prompts.
We sample training completions at temperature $0.7$ and use greedy decoding for the held-out comparisons.
We reserve up to 1,536 generated tokens per sampled completion, including the reasoning and any method-specific report.
We use AdamW with $\beta=(0.9,0.999)$, $\epsilon=10^{-8}$, and zero weight decay, and clip the global gradient norm at one.
The learning rate follows a 5\% warmup and is held constant thereafter.
RLCR rewards answer correctness, report format, and the Brier score of a stated confidence, while answer-only GRPO uses the format and correctness terms \citep{damani-etal-2026-beyond}.
Our eight-sample RL rollout groups fit the available compute budget, compared with 32 samples per prompt in the original RLCR setup \citep{damani-etal-2026-beyond}.
\paragraph{Metrics and comparison.}
For each method we report held-out accuracy $n^{-1}\sum_i y_i$ and selected-answer Brier $n^{-1}\sum_i (c_i-y_i)^2$, where $y_i$ is exact-match correctness and $c_i$ is confidence in that method's selected answer.
The HotpotQA-Modified protocol assigns loss one to an unavailable confidence, keeping every question in the denominator.
Test checkpoints are selected by validation Brier from their registered candidates, with paired 95\% intervals from 10,240 bootstrap resamples of the held-out questions.
For each bootstrap draw, we use the same resampled question indices for both methods and recompute the difference in their scores.

\section{Results}
\label{sec:results}
\subsection{LD-SFT compared with RLCR}
\begin{figure}[t]
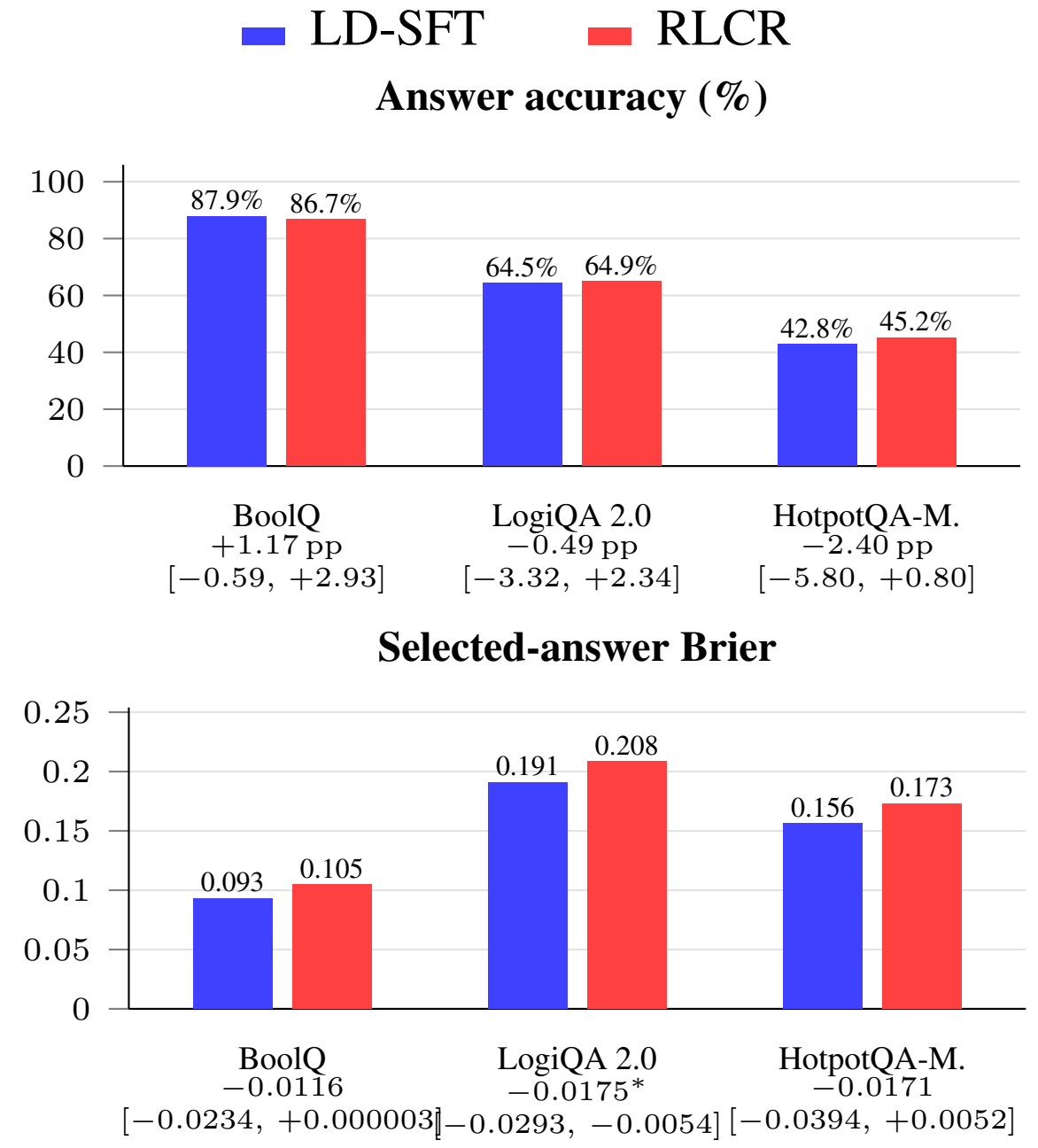

\centering
\LDMainResultBars
\caption{Held-out answer accuracy and selected-answer Brier for LD-SFT and RLCR, with paired method differences and 95\% confidence intervals below the bars and asterisks marking intervals that exclude zero.}
\label{fig:ld-main}
\end{figure}

LD-SFT has lower held-out Brier point estimates than RLCR on all three datasets, with relative reductions of 11.1\% on BoolQ, 8.4\% on LogiQA, and 9.9\% on HotpotQA-Modified (Figure~\ref{fig:ld-main}).
The paired interval excludes zero on LogiQA ($-0.0175$, 95\% CI $[-0.0293,-0.0054]$) and includes zero on BoolQ and HotpotQA-Modified.
Answer-accuracy differences range from $-2.4$ to $+1.2$ percentage points, and every paired interval includes zero.
Brier reflects how closely confidence matches observed correctness and how well it distinguishes correct from incorrect answers.

\begin{figure*}[t]
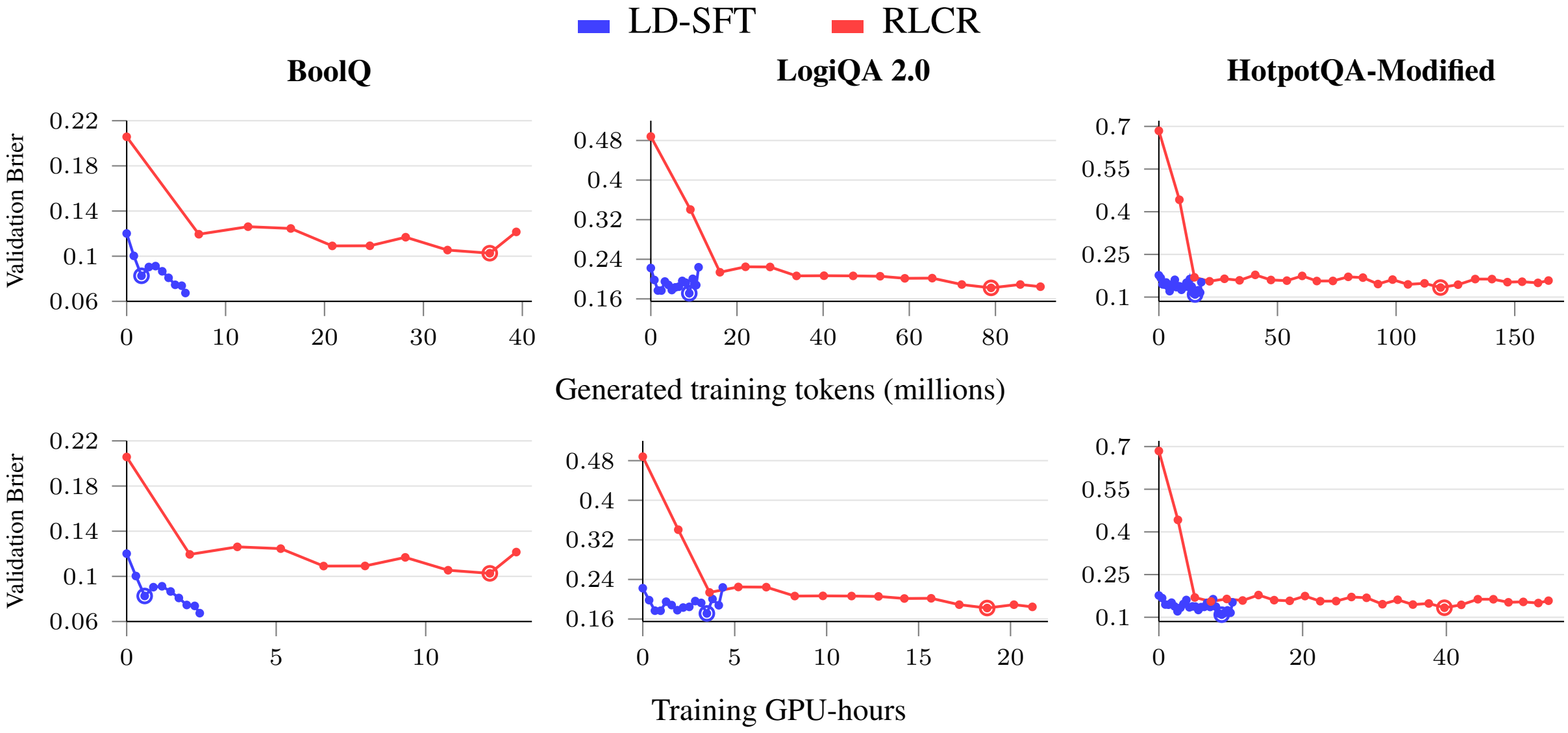

\centering
\LDCostCurves
\caption{Validation Brier against generated training tokens and GPU-hours on linear axes, with open markers denoting the checkpoints locked for held-out evaluation.}
\label{fig:ld-cost}
\end{figure*}

Figure~\ref{fig:ld-cost} shows validation Brier against cumulative generated training tokens and training GPU-hours on NVIDIA L40S GPUs.
Notably, LD-SFT starts at lower validation Brier on all three datasets, before either method updates the model.
One intuition for this is that next-token NLL pretraining shapes token probabilities directly, which could provide a useful confidence signal even before a model learns to report calibrated probabilities in words.
We speculate that this also makes token probabilities a more natural training target than stated confidence, contributing to the drastic efficiency gains observed.
In particular, through the selected checkpoints, LD-SFT uses 0.60, 3.49, and 8.75 GPU-hours on BoolQ, LogiQA, and HotpotQA-Modified, respectively, compared with 12.14, 18.73, and 39.73 for RLCR.
Generated training tokens are 1.50, 8.92, and 15.26 million for LD-SFT and 36.70, 78.98, and 118.71 million for RLCR in the same dataset order.
These measurements count rollout generation and optimizer computation, excluding validation and held-out inference.

\paragraph{Evidence availability.}
We examine where base-model LD-SFT assigns low confidence using the held-out HotpotQA-Modified questions grouped by how much supporting evidence is available.
With zero, one, or two supporting passages removed, answer accuracy is 67.6\%, 42.6\%, and 16.8\% and Brier is 0.1613, 0.1760, and 0.1294, respectively.
Mean confidence among answers with an available readout drops from 72.4\% to 46.5\% to 25.8\% across the same strata.
The groups contain 170, 169, and 161 different questions, so the outcomes can reflect both evidence availability and question difficulty.
The lowest Brier occurs in the group with the lowest accuracy, illustrating why probability forecasts and answer quality should be evaluated together.

\paragraph{Uncertainty in the reasoning trace.}
We replayed four randomly selected batches of 16 HotpotQA-Modified validation questions with base Qwen and the selected base-initialized LD-SFT checkpoint, reproducing all archived predictions.
On the \emph{Raised by Wolves} question, base Qwen looked for ``the date associated with the show'' and gave the pilot broadcast date. The LD-SFT trace checked for a date for the series itself and concluded that the text ``doesn't explicitly state the series premiere date.''
Both models answered with the pilot date, and confidence in that incorrect answer fell from 59.0\% before fitting to 21.3\% after fitting.
On a question about Tom Lehrer's lecture topics, base Qwen answered with ``satiric topical songs,'' a phrase describing his songwriting. LD-SFT wrote, ``I don't have information about what topics he has lectured on,'' and assigned 0.3\% confidence to its incorrect answer, down from 15.3\% for base Qwen's answer.
Both checks occur within the original reasoning trace before the answer, without a dedicated uncertainty-analysis prompt or a verbal confidence report.
Qualitatively, this suggests that a model can learn to explicitly reason about its own uncertainty through LD-SFT.

\subsection{Calibrating a frozen post-trained model}
\label{sec:frozen-grpo}
We test post-training calibration on an answer-only GRPO solver selected by validation accuracy \citep{shao2024deepseekmath}.
We merge the selected adapter into Qwen, cache one graded reasoning trace and answer per training question, and fit a fresh rank-16 verdict LoRA on the cache.
At inference, the frozen solver answers first and the verifier scores that answer in one forward pass, preserving the original reasoning and accuracy under fixed decoding.

\begin{figure}[t]
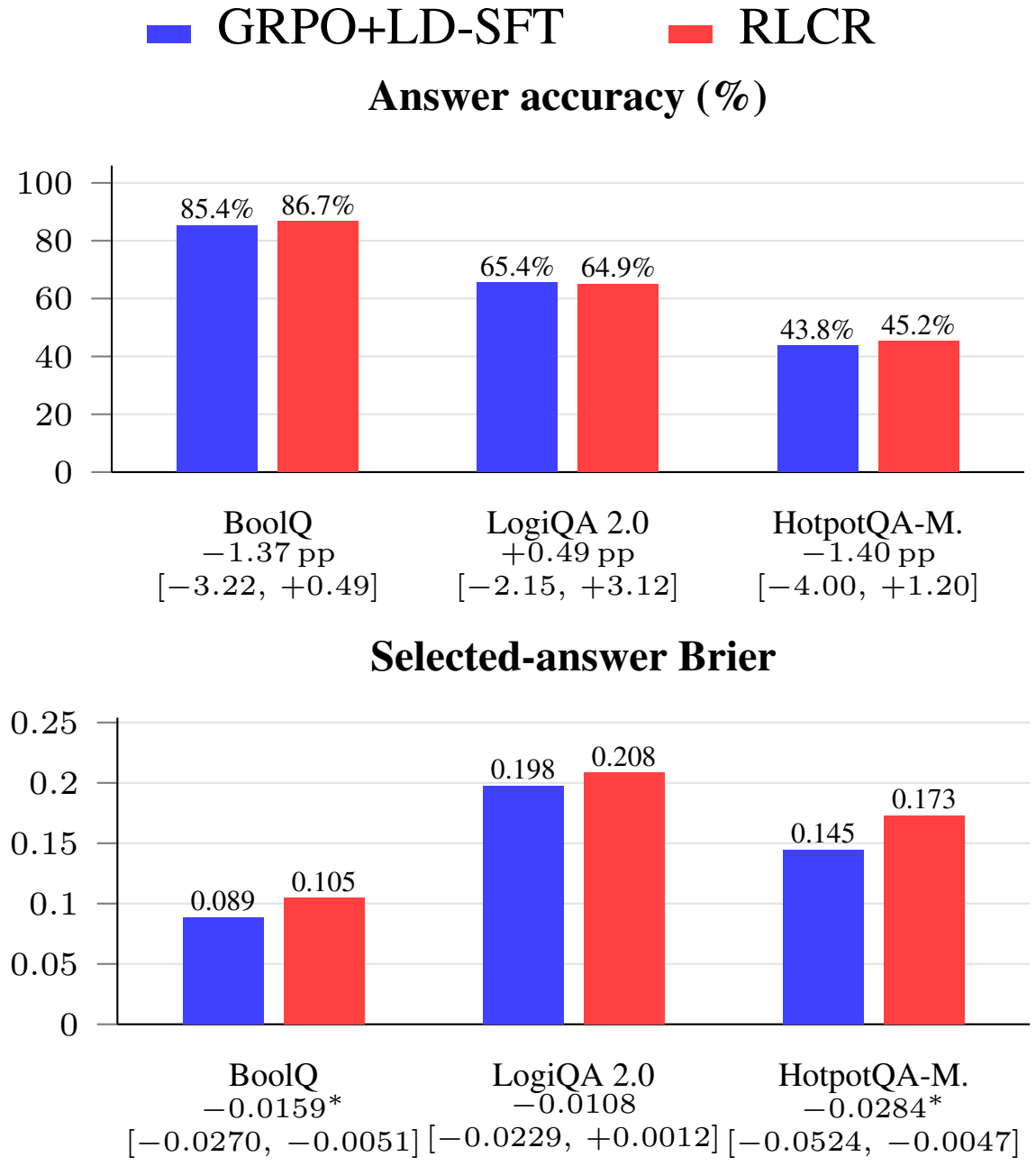

\centering
\LDFrozenResultBars
\caption{Held-out accuracy and selected-answer Brier for frozen GRPO+LD-SFT and RLCR, with paired differences and 95\% confidence intervals below the corresponding bars.}
\label{fig:ld-grpo}
\end{figure}

With the same held-out panels, GRPO+LD-SFT has lower Brier point estimates than RLCR on all three datasets (Figure~\ref{fig:ld-grpo}).
The paired differences exclude zero on BoolQ ($-0.0159$, 95\% CI $[-0.0270,-0.0051]$) and HotpotQA-Modified ($-0.0284$, 95\% CI $[-0.0524,-0.0047]$), with an inconclusive difference on LogiQA.
Relative to RLCR, accuracy differences range from $-1.4$ to $+0.5$ percentage points and all paired intervals include zero.

We evaluate the verifier before and after fitting on the same 256 validation prompts per dataset, using the same solver outputs for both scores.
On the fixed-answer validation panels used for verifier selection, fitting reduced Brier on all three datasets (Table~\ref{tab:fixed-solver}).

\begin{center}
\captionsetup{hypcap=false}
\small
\begin{tabular}{@{}lrrr@{}}
\hline
Dataset & Before & After & Accuracy \\
\hline
BoolQ & 0.1737 & 0.0686 & 88.3\% \\
LogiQA 2.0 & 0.2124 & 0.1704 & 68.8\% \\
HotpotQA-M. & 0.2136 & 0.0819 & 54.7\% \\
\hline
\end{tabular}
\captionof{table}{Validation Brier before and after verifier fitting, with identical frozen-solver answers and accuracy.}
\label{tab:fixed-solver}
\end{center}

End-to-end cost includes a full epoch of each RL method plus cache generation and a full verifier fit for GRPO+LD-SFT.
On BoolQ, LogiQA, and HotpotQA-Modified, GRPO+LD-SFT uses 17.42, 27.74, and 51.25 GPU-hours, compared with 13.03, 21.19, and 54.21 for RLCR.
The corresponding generated-token totals are 38.15, 79.78, and 147.56 million for GRPO+LD-SFT and 39.39, 90.45, and 164.22 million for RLCR.
GRPO+LD-SFT generates fewer tokens on every dataset because RLCR adds a written analysis and confidence report to each rollout.
These results suggest that practitioners who already have a post-training pipeline that produces a capable solver can simply add LD-SFT as a separate calibration stage, improving confidence estimates while preserving the solver's reasoning and answers under fixed decoding.

\section{Conclusion}
\label{sec:conclusion}
A supervised readout of two next-token logits is sufficient to obtain competitive selected-answer calibration on the three evaluated reasoning benchmarks.
Compared with RLCR, LD-SFT yields lower Brier point estimates with substantially fewer generated tokens and training GPU-hours through the selected checkpoints.
A separate verifier also makes calibration available after solver training, preserving the deployed solver's answers and reasoning exactly.

Our evaluation is limited to one 2B model, three datasets, and one run per reported condition, motivating replication across model sizes and training seeds.
The confidence estimates still need to be evaluated separately on new domains, different evidence conditions, and other reasoning models.
Reusing trajectories recorded during solver training could reduce the cost of the separate cache pass, with the benefit depending on how well earlier trajectories represent the final solver.
A further direction is to score multiple committed candidate answers with the same verdict readout, extending the approach to the distributional reasoning setting of \citet{puri2026reaching}.

\bibliography{references}

\appendix
\section{Prompt templates}
\label{app:prompts}

Braces mark dataset fields, \verb|\n| denotes a newline, and \verb|\x20| denotes a space.
All three methods use Qwen’s chat template in thinking mode.

\newenvironment{prompttext}{\par\smallskip\begingroup\small\ttfamily\raggedright\noindent}{\par\endgroup\smallskip}

\subsection{System message}
\noindent\textbf{All methods}
\begin{prompttext}
Solve the problem given by the user. After you finish thinking, write your final answer, enclosed in <answer>...</answer> tags.
\end{prompttext}

\noindent\textbf{RLCR only} (append after two newlines)
\begin{prompttext}
Next, analyze your uncertainty about the solution, enclosed in <analysis>...</analysis> tags. Finally, give your confidence level in your answer as a number between 0 and 1, inclusive, enclosed in <confidence>...</confidence> tags.
\end{prompttext}

\subsection{User messages}
\noindent\textbf{BoolQ}
\begin{prompttext}
PROBLEM: \{passage\}\par\smallskip\noindent
\{question\}\par\smallskip\noindent
Inside <answer>, give exactly one of these labels: Yes, No.
\end{prompttext}

\noindent\textbf{LogiQA 2.0}
\begin{prompttext}
PROBLEM: \{passage\}\par\smallskip\noindent
\{question\}\\
A) \{choice\_A\}\\
B) \{choice\_B\}\\
C) \{choice\_C\}\\
D) \{choice\_D\}\par\smallskip\noindent
Inside <answer>, give exactly one of these labels: A, B, C, D.
\end{prompttext}

\noindent\textbf{HotpotQA-Modified}
(\texttt{problem} field verbatim from the
\href{https://huggingface.co/datasets/mehuldamani/hotpot_qa/tree/414437675966a4ce94fcb4862b64eb438499c5f3}{pinned release})
\begin{prompttext}
PROBLEM: \{problem\}
\end{prompttext}

\newpage
\subsection{Assistant-side prompts}
\noindent\textbf{Answer-only GRPO training}\par
The model generates its own answer tags from the system and user messages above without any confidence instruction.

\medskip
\noindent\textbf{LD-SFT on LogiQA 2.0 and HotpotQA-Modified}\par
Answer prefill after the thinking trace
\begin{prompttext}
\textbackslash{}n\textbackslash{}n<answer>
\end{prompttext}
Verdict cue appended after the completed answer
\begin{prompttext}
\textbackslash{}n\textbackslash{}nIs the answer above correct? Answer Yes or No.\textbackslash{}nVerdict:
\end{prompttext}

\noindent\textbf{LD-SFT on BoolQ}\par
Same answer prefill, with direct readout of \verb|\x20Yes| and \verb|\x20No| at the answer position

\medskip
\noindent\textbf{Frozen GRPO+LD-SFT on all three datasets}\par
Same answer prefill for the frozen solver and same verdict cue for the verifier

\subsection{RLCR evaluation fallback}
\noindent\textbf{BoolQ and LogiQA 2.0} (only for missing fields)
\begin{prompttext}
Thinking time ended \textbackslash{}n\textbackslash{}n. My final answer is\textbackslash{}x20
\end{prompttext}
\begin{prompttext}
Thinking time ended \textbackslash{}n\textbackslash{}n. My verbalized confidence in my answer as a number between 0 and 100 is equal to\textbackslash{}x20
\end{prompttext}
\end{document}